\pdfoutput=1
\documentclass[letterpaper]{article}

\usepackage[preprint]{aaai2027}
\usepackage[hyphens]{url}
\usepackage{graphicx}
\usepackage{natbib}
\usepackage{caption}
\usepackage{amsmath}
\usepackage{amssymb}
\usepackage{booktabs}
\copyrighttext{\fontsize{8}{9.5}\selectfont Work done during Puxin Yan's internship at D-Robotics.}
\makeatletter
\skip\footins=13pt plus 4pt minus 2pt
\skip\aaai@copyrightins=25pt plus 4pt minus 2pt
\skip\aaai@thanksins=\skip\footins
\makeatother
\title{VideoSGR: Joint Semantic--Geometric Reinforcement for 3D-Consistent Video Generation}
\author{
    \mdseries
    Puxin Yan\textsuperscript{\rm 1,2,3,*},
    Hui-Ze Tan\textsuperscript{\rm 1,*},
    Tianxin Huang\textsuperscript{\rm 1},
    Heiteur Li\textsuperscript{\rm 4},
    Xinjie Wang\textsuperscript{\rm 3},
    Zhizhong Su\textsuperscript{\rm 3},\\
    Wei Sui\textsuperscript{\rm 2},
    Liu Liu\textsuperscript{\rm 3,$\ddagger$},
    Shenghua Gao\textsuperscript{\rm 1,$\dagger$}
}
\affiliations{
    \textsuperscript{\rm 1}The University of Hong Kong \quad
    \textsuperscript{\rm 2}D-Robotics \quad
    \textsuperscript{\rm 3}Horizon Robotics \quad
    \textsuperscript{\rm 4}Sun Yat-sen University\\[0.3em]
    \textsuperscript{*}Equal contribution \quad
    \textsuperscript{$\ddagger$}Project leader \quad
    \textsuperscript{$\dagger$}Corresponding author
}

\begin{document}

\maketitle

\begin{abstract}
While current video generation models produce visually compelling results, they primarily emphasize visual realism without paying attention to the underlying 3D consistency, often leading to object deformation, semantic drift, and scene-structure instability. To address this limitation, we introduce VideoSGR, a joint semantic--geometric reinforcement framework that uses Group Relative Policy Optimization (GRPO) to post-train video generators. VideoSGR first establishes cross-frame correspondences through 3D reprojection and then evaluates semantic feature agreement and depth consistency at the corresponding locations. The resulting complementary feedback mitigates the blind spots of either constraint when used alone. To support the post-training process, we carefully curate a camera-motion-focused prompt dataset, and validate our method on two widely used video generators: Wan 2.1-1.3B and SANA-Video. Extensive experiments confirm that VideoSGR substantially improves the 3D consistency of the generated results over existing baselines without compromising visual quality.
\end{abstract}

\section{Introduction}
\label{sec:introduction}

Recent video generation models have achieved remarkable progress in visual fidelity, motion realism, and generalization
\cite{chen2024videocrafter2,yang2024cogvideox,kong2024hunyuanvideo,wan2025}.
Beyond general-purpose content creation, video generators have also been adapted to novel-view synthesis and world-consistent camera-controlled generation
\cite{yu2024viewcrafter,ren2025gen3c}.
These applications require generated observations to remain spatially coherent across views, making 3D consistency essential for representing and simulating the physical world.

Despite large-scale pretraining, current video generation models still struggle to maintain 3D consistency. Their training objectives primarily model visual distributions in pixel space without explicitly requiring different frames to admit a shared 3D explanation. Consequently, under substantial viewpoint changes or over longer temporal horizons, rigid objects may deform, scene content may drift or disappear, and global spatial layouts may become unstable even when individual frames remain visually plausible. These failures expose a fundamental gap between frame-wise realism and modeling a coherent 3D world.

\begin{figure*}[!t]
\centering
\includegraphics[width=0.94\textwidth]{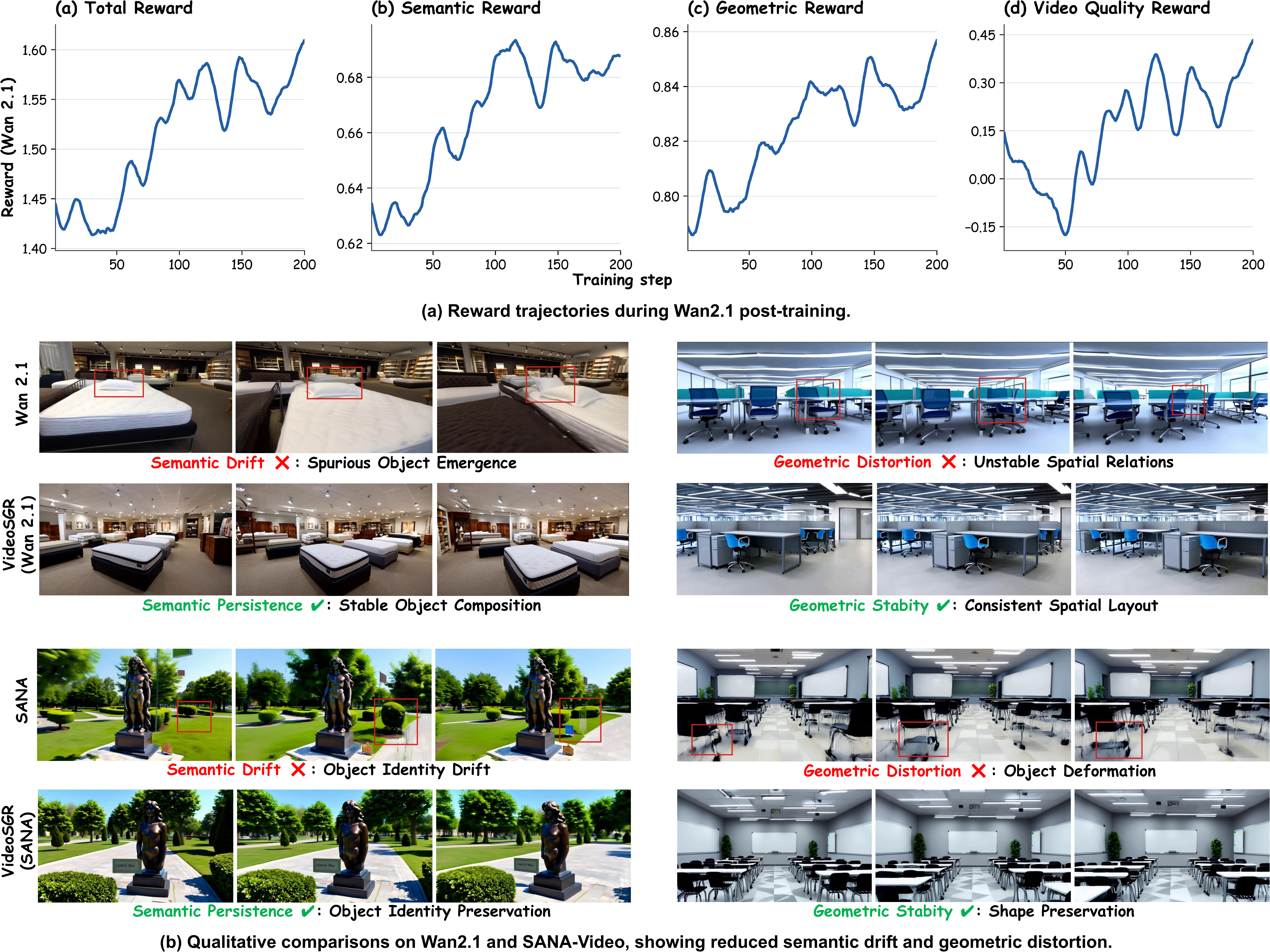}
\caption{Training dynamics and qualitative results of VideoSGR. (a) Reward trajectories during Wan2.1 post-training. (b) Representative comparisons on Wan2.1 and SANA-Video show improved semantic persistence and geometric stability.}
\label{fig:teaser}
\end{figure*}

Recent efforts to improve 3D consistency follow two main directions. Some inject explicit 3D representations into video generation, but often require geometry-augmented data, specialized architectures, or additional inference-time computation
\cite{yu2024viewcrafter,ren2025gen3c}.
Others post-train pretrained generators with geometric constraints, reconstruction objectives, or preference feedback
\cite{kupyn2025epipolar,du2026videogpa,wang2026worldr1,an2026vggrpo},
offering greater flexibility but primarily constraining geometry rather than semantic persistence. We instead view 3D consistency as requiring two complementary conditions: cross-view correspondences must preserve \textbf{semantic content} and admit a coherent \textbf{geometric explanation}.

Recent advances make this formulation practical. Dense self-supervised features and geometry-aligned feature analysis enable cross-view semantic comparison
\cite{caron2021dino,oquab2023dinov2,fu2024featup,asim2025met3r,duggal2025eval3d},
while geometry foundation models recover depth and cameras to establish annotation-free 3D correspondences
\cite{wang2024dust3r,leroy2024mast3r,wang2025vggt,lin2025depthanything3}.
Reward-driven post-training, particularly online group-relative optimization, allows video generators to directly optimize these sequence-level signals
\cite{black2023ddpo,yuan2024instructvideo,prabhudesai2024vader,liu2025flowgrpo,xue2025dancegrpo}.

Building on these observations, we introduce \textbf{VideoSGR}, a GRPO-based framework for jointly reinforcing semantic and geometric consistency in pretrained video generation models. Given a generated video, we estimate its dense depth and camera parameters and establish visibility-aware correspondences across frames through 3D reprojection. At the same valid correspondences, our semantic feedback compares dense DINO features to assess whether scene content remains semantically persistent, while our geometric feedback compares reprojected and observed depths to evaluate the geometric explainability of each correspondence. The resulting semantic and geometric rewards, together with a lightweight quality-preservation term, guide online GRPO post-training. By jointly optimizing these complementary feedback signals, VideoSGR enhances both cross-frame semantic persistence and geometric consistency, thereby improving the 3D consistency of generated videos without modifying the generator architecture or introducing additional inference-time computation. Figure~\ref{fig:teaser} shows representative training dynamics and qualitative improvements.

To support post-training, we curate a camera-motion-focused prompt dataset spanning diverse scenes and viewpoint changes. Experiments on a fixed set of 200 held-out prompts show that VideoSGR consistently improves 3D consistency across diverse scenes and camera motions while preserving visual quality and motion dynamics. Held-out Gaussian reconstruction and RAFT-based motion diagnostics further show that these gains are not accompanied by motion degradation. Ablations demonstrate that semantic and geometric reinforcement are complementary and that their joint optimization outperforms either component alone.

Our contributions are summarized as follows:
\begin{itemize}
    \item We formulate 3D consistency as joint semantic persistence and geometric stability, and design complementary correspondence-coupled rewards accordingly.
    \item We propose VideoSGR, a GRPO-based framework that leverages these complementary rewards as online post-training feedback to improve the 3D consistency of pretrained video generators.
    \item We validate VideoSGR on two widely used video generators. Extensive experiments show that it consistently outperforms existing baselines in 3D consistency while preserving visual quality and motion; ablations further confirm the complementarity of the semantic and geometric rewards.
\end{itemize}

\section{Related Work}
\label{sec:related_work}

\subsection{Video Generation Models}

Video generation models have evolved from pixel-space diffusion models to latent architectures that compress videos with variational autoencoders (VAEs), and more recently to Diffusion Transformer (DiT) backbones and flow-matching objectives
\cite{ho2022video,blattmann2023align,peebles2023dit,lipman2023flow}.
Together with large-scale video--text training, these advances have enabled modern generators to achieve remarkable visual fidelity, temporal dynamics, text alignment, and scalability
\cite{brooks2024sora,chen2024videocrafter2,yang2024cogvideox,kong2024hunyuanvideo,wan2025,chen2025sanavideo}.
However, conventional denoising and flow-matching objectives focus on modeling video distributions without explicitly enforcing a shared 3D explanation across frames. Consequently, despite their strong generation quality, modern video generators remain unreliable in 3D consistency.

\subsection{Semantic and Geometric Consistency}

Building on advances in geometry foundation models
\cite{wang2024dust3r,wang2025vggt,lin2025depthanything3},
recent methods improve 3D consistency by jointly modeling videos with depth or coordinate representations or by aligning intermediate features with geometric priors
\cite{zhang2025worldconsistent,wu2025geometryforcing,danier2025vicodr,xiang2026videoweave,bai2025geovideo,tan2026dreamworld}.
However, reliance on geometry-enriched data or scene-specific priors may limit open-domain generalization, while architectural modifications and additional geometric pipelines can increase training or inference costs.

Complementary to geometric modeling, self-supervised encoders such as DINO and DINOv2 provide dense representations with rich semantic information
\cite{caron2021dino,oquab2023dinov2}.
Recent studies combine these representations with geometric reasoning to constrain cross-view correspondences or align features in shared 3D spaces, showing that semantic features can reveal whether corresponding content remains stable across viewpoints
\cite{qian2025bridging,duggal2025eval3d,asim2025met3r}.
These findings motivate semantic representations as a complement to geometric feedback in video alignment.

\subsection{RL for Video Generation}

DDPO casts diffusion sampling as a sequential decision process, whereas Diffusion-DPO and VideoDPO learn from offline preference pairs
\cite{black2023ddpo,wallace2024diffusiondpo,liu2025videodpo}.
Flow-GRPO and DanceGRPO further extend online group-relative optimization to flow-matching and visual generation models
\cite{liu2025flowgrpo,xue2025dancegrpo}.
Recent video methods introduce geometric feedback through epipolar preferences, reconstruction errors from geometry foundation models, or online camera and reprojection rewards
\cite{kupyn2025epipolar,du2026videogpa,an2026vggrpo}.
World-R1 further demonstrates the promise of geometry-aware reinforcement learning by combining feedback from 3D foundation models and vision-language models within Flow-GRPO, improving geometric consistency while preserving visual quality and motion diversity
\cite{wang2026worldr1}.
However, existing methods do not explicitly couple dense semantic persistence with depth validity at the same geometric correspondences. VideoSGR fills this gap through correspondence-coupled semantic--geometric feedback.

\section{Method}
\label{sec:method}

\subsection{Overview}

\begin{figure*}[!t]
\centering
\includegraphics[width=0.94\textwidth]{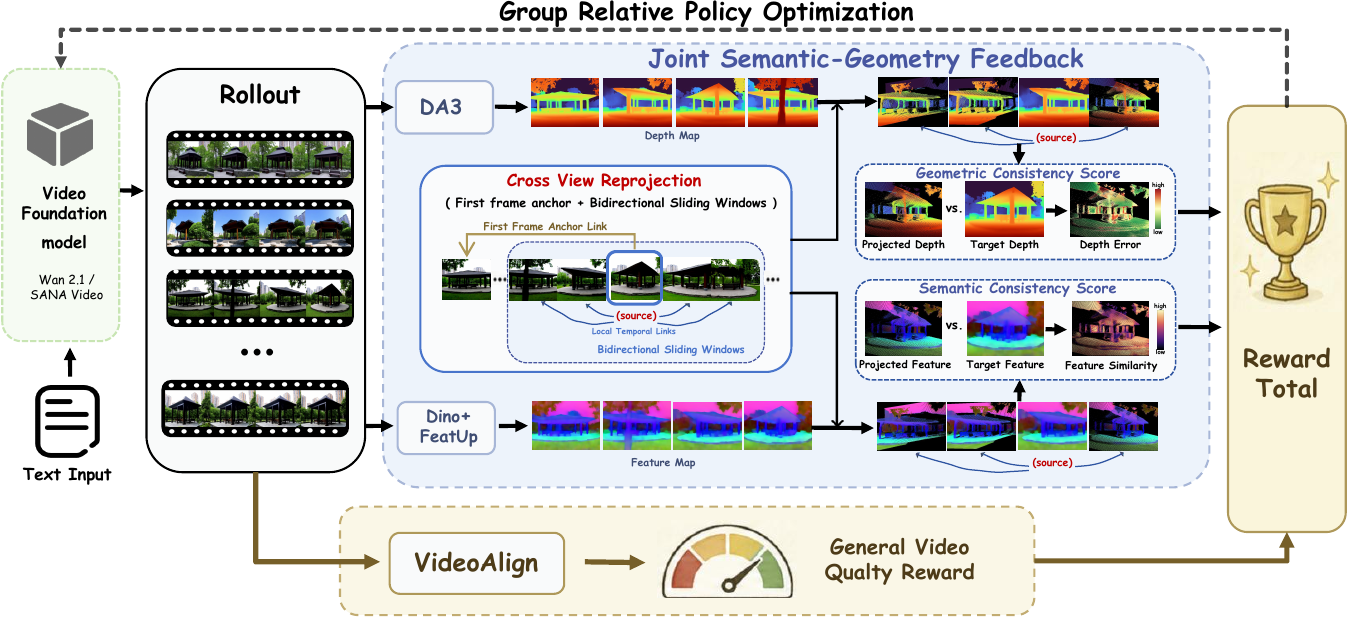}
\caption{Overview of VideoSGR. Visibility-aware reprojection establishes shared cross-view correspondences for grouped rollouts, where depth and DINO feature agreement provide geometric and semantic rewards. Together with VideoAlign quality feedback, they guide reference-regularized GRPO updates.}
\label{fig:method}
\end{figure*}

In this section, we present VideoSGR, a reinforcement-learning-based post-training framework that improves the 3D consistency of pretrained video generators through joint semantic--geometric feedback. Given a generated video, VideoSGR establishes visibility-aware cross-frame correspondences through 3D reprojection and measures dense semantic feature agreement and depth reprojection consistency at the same corresponding locations, yielding complementary semantic and geometric feedback. These signals are combined with a general video-quality reward and optimized within a DanceGRPO-based framework~\cite{xue2025dancegrpo} with reference-policy regularization. Figure~\ref{fig:method} summarizes the overall pipeline.

\subsection{Preliminaries}

DanceGRPO formulates iterative denoising as a Markov decision process and extends Group Relative Policy Optimization (GRPO)~\cite{shao2024deepseekmath} to visual generation~\cite{xue2025dancegrpo}. For rectified-flow generators, it replaces selected deterministic ODE steps with stochastic SDE transitions to enable exploration and tractable policy optimization.

\paragraph{SDE-based stochastic sampling.}
Let $v_\theta$ denote the velocity field and $g_\theta$ its score estimate. The reverse process is
\begin{equation}
\mathrm d z_\sigma
=
\left[
v_\theta(z_\sigma,\sigma,c)
-\frac{\eta^2}{2}g_\theta(z_\sigma,\sigma,c)
\right]\mathrm d\sigma
+\eta\,\mathrm d\bar w_\sigma ,
\label{eq:sde_cont}
\end{equation}
where $\eta$ controls stochasticity and $\bar w_\sigma$ is a reverse-time Wiener process. For a decreasing schedule $\sigma_k>\sigma_{k+1}$ with $\Delta\sigma_k=\sigma_{k+1}-\sigma_k<0$, Euler--Maruyama discretization gives
\begin{equation}
\begin{aligned}
z_{k+1}
&=z_k
+\left[
v_\theta(z_k,k,c)
-\frac{\eta^2}{2}g_\theta(z_k,k,c)
\right]\Delta\sigma_k\\
&\quad+\eta\sqrt{-\Delta\sigma_k}\,\epsilon_k,
\qquad
\epsilon_k\sim\mathcal N(0,\mathbf I).
\end{aligned}
\label{eq:sde}
\end{equation}
This tractable Gaussian transition is applied to selected early denoising steps $\mathcal K$; the remaining steps follow the deterministic flow trajectory.

\paragraph{Group relative policy optimization.}
For each prompt $c$, the policy samples $G$ videos $\{V_i\}_{i=1}^{G}$ with terminal rewards $R_i=R(V_i,c)$. Their group-relative advantages are
\begin{equation}
\hat A_i
=
\frac{
R_i-\operatorname{mean}\!\left(\{R_j\}_{j=1}^{G}\right)
}{
\operatorname{std}\!\left(\{R_j\}_{j=1}^{G}\right)+\epsilon
}.
\label{eq:grpo_adv}
\end{equation}
Here $\epsilon$ ensures numerical stability. Since $R_i$ is observed only after generation, $\hat A_i$ is shared across all optimized transitions of trajectory $i$. DanceGRPO maximizes
{\small
\begin{equation}
\begin{aligned}
\mathcal J_{\mathrm{GRPO}}(\theta)
&=
\mathbb E\!\Biggl[
\frac{1}{G|\mathcal K|}
\sum_{i=1}^{G}\sum_{k\in\mathcal K}\\[-0.2em]
&\quad
\min\!\Bigl(
r_{i,k}(\theta)\hat A_i,\,
\operatorname{clip}\!\left(
r_{i,k}(\theta),1-\varepsilon,1+\varepsilon
\right)\hat A_i
\Bigr)
\Biggr].
\end{aligned}
\label{eq:grpo_obj}
\end{equation}
}
Here $r_{i,k}$ is the transition-likelihood ratio between the current and rollout policies, and $\varepsilon$ is the clipping threshold. We next define the feedback used to construct $R_i$.

\subsection{Reward}

Given a generated video $V=\{I_t\}_{t=0}^{T-1}$ and its prompt $c$, VideoSGR constructs the video-level reward as
\begin{equation}
\begin{aligned}
R(V,c)
&=\lambda_{\mathrm{geo}}R_{\mathrm{geo}}(V)
+\lambda_{\mathrm{sem}}R_{\mathrm{sem}}(V)\\
&\quad+\lambda_{\mathrm{qual}}R_{\mathrm{qual}}(V,c).
\end{aligned}
\label{eq:reward}
\end{equation}
The geometric reward evaluates whether cross-frame correspondences admit a coherent depth-based 3D explanation, while the semantic reward determines whether the corresponding regions preserve their content. A low-weight general video-quality reward discourages consistency optimization from degrading the visual, motion, and prompt-alignment capabilities of the pretrained generator.

\paragraph{Geometric consistency reward.}
We apply a frozen Depth Anything 3 (DA3) geometry foundation model
\cite{lin2025depthanything3}
to all frames jointly, obtaining a depth map $D_t$, camera intrinsics $K_t$, world-to-camera extrinsics $E_t$, and confidence map $C_t$ for each frame. For a pixel $p$ in source frame $s$, we back-project it into 3D and reproject it into target frame $t$:
\begin{equation}
\begin{aligned}
x_{s\rightarrow t}(p)
&=\left[
E_tE_s^{-1}
\begin{pmatrix}
D_s(p)K_s^{-1}\tilde p\\
1
\end{pmatrix}
\right]_{1:3},\\
\big(\hat p_{s\rightarrow t},\hat z_{s\rightarrow t}(p)\big)
&=\left(
\Pi\!\left(K_tx_{s\rightarrow t}(p)\right),
[x_{s\rightarrow t}(p)]_z
\right).
\end{aligned}
\label{eq:reprojection}
\end{equation}
Here $\Pi(\cdot)$ denotes perspective division. We retain confident projections with valid positive depth and in-bound target coordinates, resolve occlusions using a forward z-buffer, and discard frame pairs with insufficient overlap. The resulting valid correspondences are recorded by a visibility mask $M_{s\rightarrow t}$ shared by both reward branches.

For every valid correspondence, we compare the reprojected source depth with the depth observed in the target frame:
\begin{equation}
\begin{gathered}
q^{\mathrm{geo}}_{s,t}(p)
=\exp\!\left(
-\frac{
\left|\hat z_{s\rightarrow t}(p)
-D_t(\hat p_{s\rightarrow t})\right|
}{
D_t(\hat p_{s\rightarrow t})+\epsilon
}
\right),
\\[-0.2em]
p\in M_{s\rightarrow t}.
\end{gathered}
\label{eq:geometry}
\end{equation}
The pairwise geometric score averages the lowest-scoring $15\%$ of valid pixels to emphasize localized failures. Both reward branches use first-frame anchors to measure long-range drift and bidirectional sliding windows for local and medium-range consistency. For $b\in\{\mathrm{geo},\mathrm{sem}\}$, we combine them as
\begin{equation}
R_b(V)=
\frac{1}{2}R_b^{\mathrm{anc}}(V)
+\frac{1}{2}R_b^{\mathrm{win}}(V).
\label{eq:temporal}
\end{equation}
Here $R_b^{\mathrm{anc}}$ and $R_b^{\mathrm{win}}$ denote the scores aggregated over first-frame anchor pairs and bidirectional sliding-window pairs, respectively.
Sliding-window scores are averaged per source and then across sources, preventing those with more valid neighbors from dominating. Applying this source-balanced aggregation to the geometric pair scores yields $R_{\mathrm{geo}}$.

\paragraph{Semantic consistency reward.}
To evaluate content over the same correspondences, we extract DINO ViT-S/16 patch features
\cite{caron2021dino}
and upsample them with FeatUp
\cite{fu2024featup}
to the native depth resolution. Denoting the resulting dense feature map by
$F_t=\mathcal U(\phi_{\mathrm{DINO}}(I_t))$, we evaluate semantic discrepancy at the geometry-induced correspondences:
\begin{equation}
d^{\mathrm{sem}}_{s,t}(p)
=1-\frac{
F_s(p)^\top F_t(\hat p_{s\rightarrow t})
}{
\|F_s(p)\|_2
\|F_t(\hat p_{s\rightarrow t})\|_2
},
\quad p\in M_{s\rightarrow t}.
\label{eq:semantic}
\end{equation}
For pair set $\mathcal P$, let $\operatorname{Agg}_{\mathcal P}$ average the largest $15\%$ of valid dissimilarities per pair and then apply the same source-balanced aggregation. 
$R_{\mathrm{sem}}^{\mathcal P}
=\max(0,1-\operatorname{Agg}_{\mathcal P}
(d^{\mathrm{sem}}_{s,t}))$;
combining the anchor and window terms with Eq.~\eqref{eq:temporal} gives $R_{\mathrm{sem}}$.

\paragraph{General video quality reward.}
We use the Overall score of a frozen VideoAlign model
\cite{liu2025videoalign}
as a low-weight quality reward $R_{\mathrm{qual}}(V,c)$. This term remains secondary to the semantic--geometric objective but penalizes samples with degraded appearance, unnatural motion, or poor text alignment.

\subsection{Policy Optimization}

The reward components in Eq.~\eqref{eq:reward} are combined before group normalization in Eq.~\eqref{eq:grpo_adv}, producing a unified advantage while preserving their relative weights.

Reward optimization may drive the policy away from useful visual and motion priors of the pretrained generator. We therefore retain the initial generator as a frozen reference policy $\pi_{\mathrm{ref}}$. At each optimized transition, the current and reference policies share the same isotropic SDE variance but predict different transition means. Their dimension-normalized KL divergence is
\begin{equation}
\bar D_{\mathrm{KL}}^{\,i,k}
=
\frac{
\|\mu_\theta^{i,k}-\mu_{\mathrm{ref}}^{i,k}\|_2^2
}{
2d(\sigma_{\mathrm{SDE}}^k)^2
},
\label{eq:kl}
\end{equation}
where $d$ is the number of latent dimensions, $\mu_\theta^{i,k}$ and $\mu_{\mathrm{ref}}^{i,k}$ are the current and reference transition means, and $(\sigma_{\mathrm{SDE}}^k)^2=\eta^2(\sigma_k-\sigma_{k+1})$ is their shared variance.

The final training loss is
\begin{equation}
\mathcal L(\theta)
=-\mathcal J_{\mathrm{GRPO}}(\theta)
+\beta\,
\mathbb E_{i,k\in\mathcal K}
\left[\bar D_{\mathrm{KL}}^{\,i,k}\right],
\label{eq:objective}
\end{equation}
where $\beta$ controls the strength of reference regularization. The joint reward determines the optimization direction, while the KL term limits excessive policy drift.

\section{Experiments}
\label{sec:experiments}
\begin{table*}[!t]
\centering
{\small
\setlength{\tabcolsep}{5pt}
\begin{tabular*}{0.96\textwidth}{@{\extracolsep{\fill}}lcccccc@{}}
\toprule
& \multicolumn{3}{c}{Scene-Level Consistency} &
\multicolumn{2}{c}{Inter-Frame Consistency} & Motion \\
\cmidrule(lr){2-4}\cmidrule(lr){5-6}\cmidrule(l){7-7}
Method & PSNR $\uparrow$ & SSIM $\uparrow$ & LPIPS $\downarrow$ &
Geo Global $\uparrow$ & Feature Sim $\uparrow$ & RAFT Flow \\
\midrule
GeoVideo & 22.66 & 0.780 & 0.231 & 0.637 & 0.361 & 16.33 \\
VideoGPA & \underline{26.80} & \underline{0.870} & \underline{0.114} &
\underline{0.866} & \underline{0.796} & 0.896 \\
DreamWorld & 22.35 & 0.780 & 0.183 & 0.804 & 0.562 & 6.763 \\
\midrule
SANA-Video Base & 20.34 & 0.764 & 0.230 & 0.796 & 0.497 & 4.563 \\
\textbf{VideoSGR (SANA-Video)} & 23.58 & 0.855 & 0.156 &
0.836 & 0.723 & 4.266 \\
Wan2.1 Base & 25.49 & 0.846 & 0.149 & 0.841 & 0.747 & 2.876 \\
\textbf{VideoSGR (Wan2.1)} & \textbf{28.13} & \textbf{0.884} &
\textbf{0.113} & \textbf{0.921} & \textbf{0.837} & 2.690 \\
\bottomrule
\end{tabular*}
}
\caption{Scene-level, inter-frame, and motion evaluation on 200 prompts. Higher is better except LPIPS. Best and second-best consistency results are bold and underlined, respectively; RAFT Flow is a non-monotonic motion diagnostic.}
\label{tab:3d}
\end{table*}

\begin{figure*}[!t]
\centering
\includegraphics[width=0.94\textwidth]{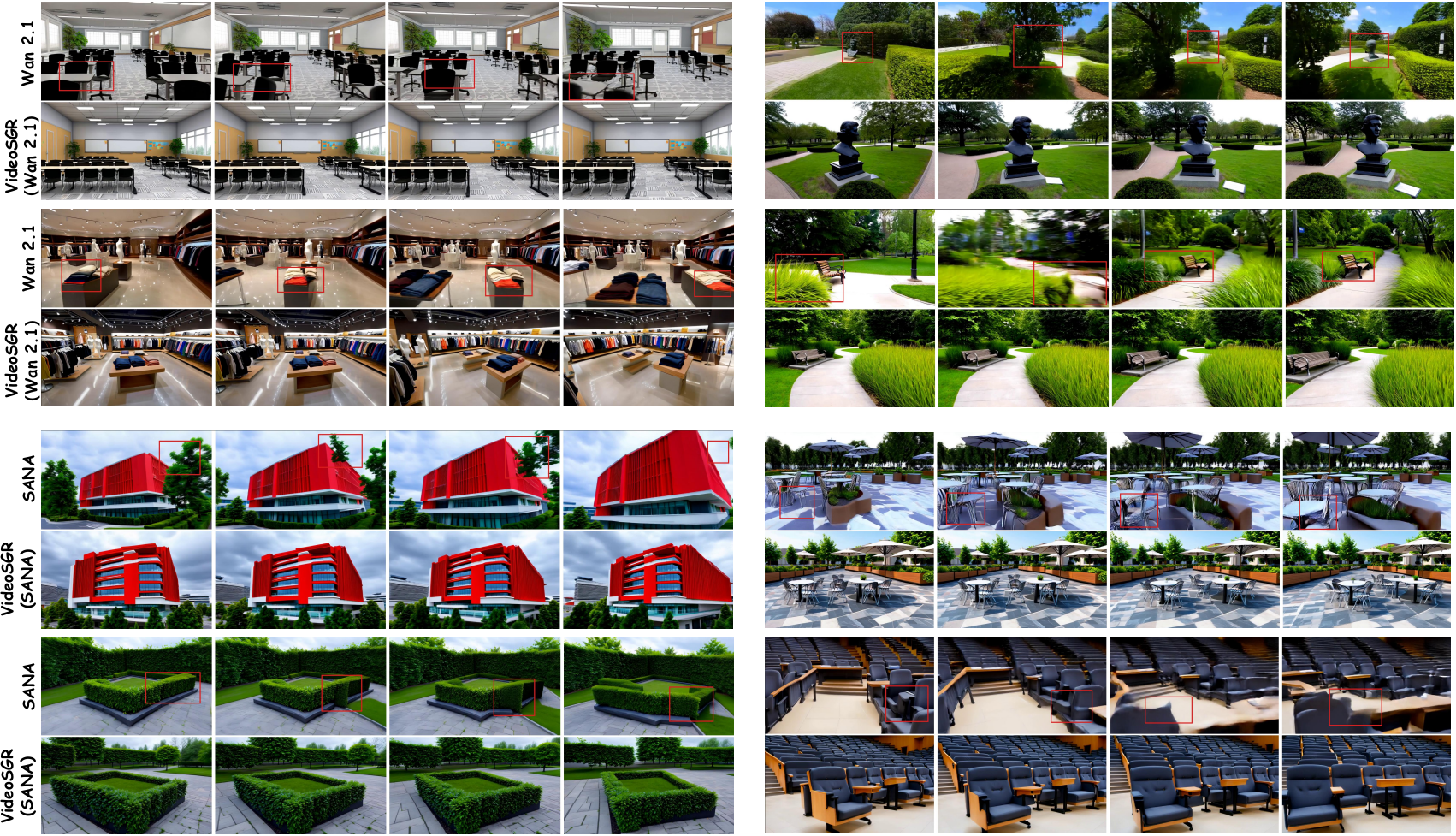}
\caption{Qualitative comparison under viewpoint changes. VideoSGR better preserves object identity, surface content, and scene structure than the corresponding pretrained models.}
\label{fig:qualitative}
\end{figure*}
\subsection{Setup}

\paragraph{Training and evaluation data.}
Following VideoGPA's use of text conditions derived from real-world scene videos
\cite{du2026videogpa},
we randomly sample 1,800 scenes from DL3DV
\cite{ling2023dl3dv}
and use 1,600 for post-training, with the remaining 200 forming a disjoint test set.

\paragraph{Training details.}
We instantiate VideoSGR on two pretrained video generators, Wan2.1-T2V-1.3B
\cite{wan2025}
and SANA-Video-2B
\cite{chen2025sanavideo}. Each training step contains eight prompts, with eight videos sampled per prompt, resulting in 64 rollout videos. We optimize all parameters of each video Transformer using AdamW~\cite{loshchilov2019adamw} and post-train each model for 200 steps on 32 NVIDIA H20 GPUs. Detailed training configurations are provided in the supplementary material.

\paragraph{Baselines.}
We first compare VideoSGR with the corresponding pretrained Wan2.1 and SANA-Video models to assess whether post-training improves the 3D consistency of each base model. We further include three representative methods for 3D-consistent video generation: VideoGPA
\cite{du2026videogpa},
GeoVideo
\cite{bai2025geovideo},
and DreamWorld
\cite{tan2026dreamworld},
to evaluate VideoSGR against existing approaches. Although World-R1
\cite{wang2026worldr1}
is closely related, we do not include it in the quantitative comparison because its official release does not provide trained checkpoints at the time of submission. For each evaluated method, we use its recommended inference configuration.

\paragraph{Evaluation.}
We evaluate 3D consistency using held-out Gaussian reconstruction and VGGT-based inter-frame correspondence metrics, with RAFT as a motion diagnostic. Six VBench dimensions and a blind human study assess generation quality and perceptual 3D consistency. For each method, we report automatic metrics averaged over 600 videos generated from 200 prompts with three independent seeds.

\subsection{3D Consistency and Motion Preservation}

\paragraph{3D consistency evaluation.}
At the scene level, a frozen VGGT
\cite{wang2025vggt}
estimates geometry and cameras; we fit a Gaussian representation with Nerfstudio's Splatfacto implementation~\cite{tancik2023nerfstudio} on 80\% of the frames and evaluate the remaining 20\% as held-out views using PSNR, SSIM, and LPIPS~\cite{wang2004ssim,zhang2018lpips}. At the inter-frame level, Geo Global measures depth-reprojection consistency, while Feature Sim compares dense DINO features at VGGT-induced correspondences. Using VGGT instead of DA3 separates the geometry backbone used for evaluation from that used to construct the training reward. Finally, RAFT-Large
\cite{teed2020raft}
measures adjacent-frame optical-flow magnitude to diagnose potential motion degradation.

\paragraph{Quantitative comparison.}
As Table~\ref{tab:3d} illustrates, VideoSGR improves all five 3D-consistency metrics on both generators. Compared to their respective base models, it increases PSNR by 2.643 and 3.240 dB and Feature Sim by 0.090 and 0.226 on Wan2.1 and SANA-Video, respectively. VideoSGR (Wan2.1) achieves the best result among all evaluated methods on every scene-level and inter-frame metric, yielding consistent gains across generator architectures and evaluation levels.

RAFT magnitudes change from 2.876 to 2.690 on Wan2.1 and from 4.563 to 4.266 on SANA-Video, retaining approximately 93.5\% of the base-model motion magnitude. Thus, the consistency gains are not accompanied by motion degradation; because RAFT measures total pixel displacement, the modest reduction may partly reflect less texture and semantic drift rather than weaker intended motion.

\paragraph{Qualitative comparison.}
Figure~\ref{fig:qualitative} shows that, under viewpoint changes, pretrained models exhibit object deformation, semantic drift, and scene-structure instability, whereas VideoSGR better preserves object identity, surface content, and spatial layout across frames.

\subsection{Video Generation Quality}

Improving 3D consistency should not compromise the generation capability of the base model. We therefore use six dimensions from VBench
\cite{huang2024vbench}
to evaluate content persistence, visual quality, and temporal stability.

\begin{table*}[!t]
\centering
{\small
\begin{tabular*}{0.96\textwidth}{@{\extracolsep{\fill}}lcccccc@{}}
\toprule
Method & Subject $\uparrow$ & Background $\uparrow$ & Aesthetic $\uparrow$ &
Imaging $\uparrow$ & Flicker $\uparrow$ & Smoothness $\uparrow$ \\
\midrule
GeoVideo & 0.896 & 0.930 & 0.476 & 0.549 & 0.941 & 0.973 \\
VideoGPA & \underline{0.970} & \underline{0.968} & 0.499 &
\textbf{0.761} & \textbf{0.979} & \underline{0.992} \\
DreamWorld & 0.939 & 0.933 & 0.489 & 0.725 & 0.946 & 0.977 \\
\midrule
SANA-Video Base & 0.955 & 0.948 & 0.537 & 0.714 & 0.965 & 0.984 \\
\textbf{VideoSGR (SANA-Video)} & 0.966 & 0.960 & 0.537 &
0.713 & 0.966 & 0.984 \\
Wan2.1 Base & 0.967 & 0.952 & \underline{0.540} &
\underline{0.754} & 0.967 & 0.985 \\
\textbf{VideoSGR (Wan2.1)} & \textbf{0.985} & \textbf{0.975} &
\textbf{0.547} & 0.749 & \underline{0.973} & \textbf{0.993} \\
\bottomrule
\end{tabular*}
}
\caption{Generation quality measured by VBench. Best and second-best results are bold and underlined, respectively.}
\label{tab:vbench}
\end{table*}

As shown in Table~\ref{tab:vbench}, VideoSGR improves five of the six dimensions on Wan2.1 and achieves the best Subject Consistency, Background Consistency, Aesthetic Quality, and Motion Smoothness, while Imaging Quality changes only slightly from 0.754 to 0.749. On SANA-Video, VideoSGR likewise improves content consistency while largely preserving the original visual quality and temporal stability.

\subsection{Human Evaluation}

\begin{table*}[!t]
\centering
{\small
\setlength{\tabcolsep}{2.5pt}
\begin{tabular*}{0.96\textwidth}{@{\extracolsep{\fill}}lccccccccc@{}}
\toprule
& \multicolumn{3}{c}{Feedback} &
\multicolumn{3}{c}{Scene-Level Consistency} &
\multicolumn{3}{c}{Generation Quality} \\
\cmidrule(lr){2-4}\cmidrule(lr){5-7}\cmidrule(l){8-10}
Variant & Sem. & Geo. & VA & PSNR $\uparrow$ & SSIM $\uparrow$ &
LPIPS $\downarrow$ & Aesthetic $\uparrow$ & Imaging $\uparrow$ &
Smoothness $\uparrow$ \\
\midrule
Wan2.1 Base & -- & -- & -- &
25.49 & 0.846 & 0.149 & 0.540 & 0.754 & 0.985 \\
\textbf{Full model} & $\checkmark$ & $\checkmark$ & $\checkmark$ &
28.13 & 0.884 & 0.113 & 0.547 & 0.749 & 0.993 \\
w/o Semantic & -- & $\checkmark$ & $\checkmark$ &
25.96 & 0.855 & 0.135 & 0.549 & 0.744 & 0.989 \\
w/o Geometry & $\checkmark$ & -- & $\checkmark$ &
26.73 & 0.869 & 0.124 & 0.541 & 0.748 & 0.986 \\
w/o VideoAlign & $\checkmark$ & $\checkmark$ & -- &
28.36 & 0.897 & 0.116 & 0.513 & 0.737 & 0.971 \\
\bottomrule
\end{tabular*}
}
\caption{Ablation of semantic, geometric, and VideoAlign feedback on Wan2.1 over 200 prompts.}
\label{tab:ablation}
\end{table*}

Automatic metrics may not fully reflect human perception of 3D consistency. We therefore invited 25 participants to conduct a blind study on 40 randomly sampled test prompts. For each prompt, participants viewed five anonymized videos generated by Wan2.1 Base, VideoGPA, GeoVideo, DreamWorld, and VideoSGR, and independently selected the result with the best visual quality and the strongest 3D consistency. The complete evaluation criteria are provided in the supplementary material.

\begin{table}[!t]
\centering
{\small
\setlength{\tabcolsep}{3pt}
\begin{tabular*}{0.96\columnwidth}{@{\extracolsep{\fill}}lcc@{}}
\toprule
Method & Visual Quality $\uparrow$ & 3D Consistency $\uparrow$ \\
\midrule
Wan2.1 Base & 22.7 & 10.7 \\
VideoGPA & 23.4 & 22.4 \\
GeoVideo & 8.1 & 5.0 \\
DreamWorld & 10.6 & 5.6 \\
\textbf{VideoSGR (Wan2.1)} & \textbf{35.2} & \textbf{56.3} \\
\bottomrule
\end{tabular*}
}
\caption{Human preference results on 40 randomly sampled prompts. We report the percentage of votes from 25 participants for visual quality and 3D consistency; higher is better.}
\label{tab:human}
\end{table}

As shown in Table~\ref{tab:human}, VideoSGR receives 35.2\% of the visual-quality votes and 56.3\% of the 3D-consistency votes, outperforming the corresponding runners-up by 11.8 and 33.9 percentage points, respectively. These results indicate that the consistency improvements of VideoSGR are clearly perceptible to human observers and are accompanied by a substantial improvement in visual quality.

\subsection{Ablation Studies}

\begin{figure}[t]
    \centering
    \includegraphics[width=0.94\columnwidth]{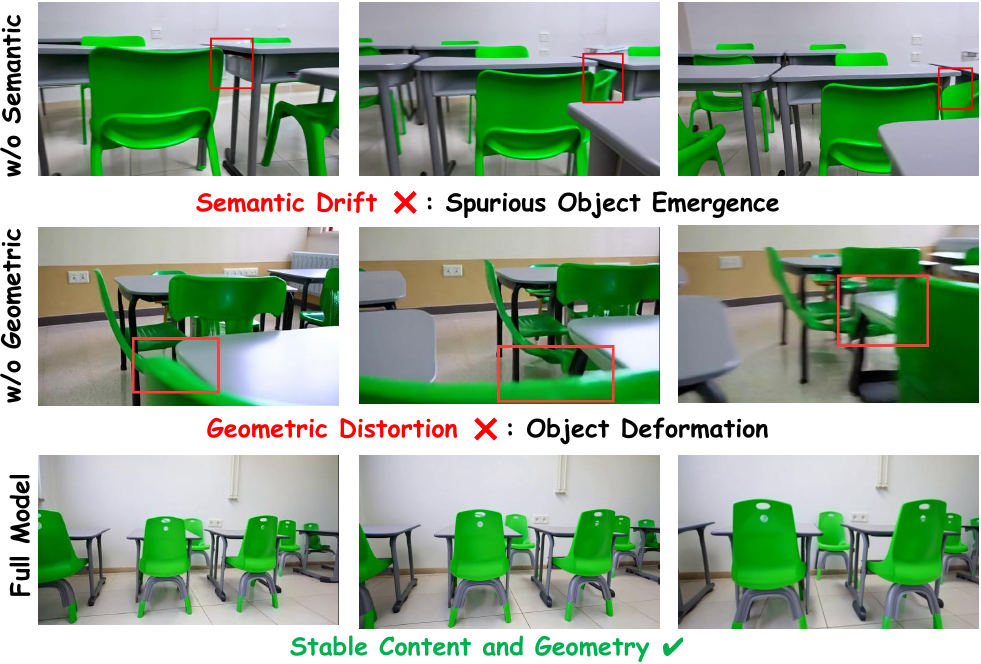}
    \caption{Qualitative ablation of consistency feedback. Removing semantic feedback introduces spurious content, while removing geometric feedback causes object deformation; their combination preserves both content and structure.}
    \label{fig:ablation_qualitative}
\end{figure}

We ablate the semantic, geometric, and VideoAlign feedback on Wan2.1 under otherwise identical GRPO settings. Table~\ref{tab:ablation} reports held-out Gaussian reconstruction and VBench results, while Figure~\ref{fig:ablation_qualitative} visualizes the complementary failure modes of semantic and geometric feedback.

\paragraph{Semantic--geometric complementarity.}
Removing either consistency branch degrades all three Gaussian reconstruction metrics. Omitting semantic or geometric feedback reduces PSNR by 2.170 and 1.400 dB, respectively, with corresponding degradation in SSIM and LPIPS. Although semantic feedback has a larger marginal effect in this setting, both signals provide non-redundant constraints. As shown in Figure~\ref{fig:ablation_qualitative}, removing semantic feedback preserves the approximate spatial layout but introduces spurious content, whereas removing geometric feedback retains recognizable content but causes object deformation. Joint evaluation over shared reprojection correspondences therefore better preserves both scene content and 3D structure.

\paragraph{Role of VideoAlign.}
Removing VideoAlign slightly improves PSNR and SSIM but reduces Aesthetic Quality from 0.547 to 0.513, Imaging Quality from 0.749 to 0.737, and Motion Smoothness from 0.993 to 0.971. Some rollouts also exhibit periodic back-and-forth motion and temporal jitter, suggesting that the policy exploits consistency feedback through unnatural dynamics. VideoAlign discourages such reward hacking, allowing the full model to better balance 3D consistency, perceptual quality, and motion naturalness.

\section{Conclusion}
\label{sec:conclusion}

We presented \textbf{VideoSGR}, a GRPO-based post-training framework that improves 3D consistency by jointly reinforcing semantic persistence and geometric explainability over visibility-aware reprojection correspondences. Combined with a common video-quality reward, this feedback aligns pretrained video generators without architectural modifications or additional inference-time cost. VideoSGR substantially improves 3D consistency while preserving visual quality and non-trivial motion, consistently outperforming competing methods across 3D-consistency evaluations. Quantitative and qualitative ablations further show that semantic and geometric feedback address complementary failure modes and that jointly optimizing them is key to the observed gains. We hope VideoSGR offers a practical post-training approach for video generators that model a more coherent 3D world.

\bibliography{references}

\end{document}